\documentclass[preprint,12pt,authoryear]{elsarticle}
\usepackage{amsmath,amssymb,booktabs,graphicx}
\usepackage[table]{xcolor}
\usepackage{placeins}
\usepackage{caption}
\newcolumntype{G}{>{\columncolor{gray!10}}r}
\usepackage[hidelinks]{hyperref}
\biboptions{round,authoryear}
\newcommand{\ind}{\mathbb{I}}

\journal{Measurement}
\makeatletter
\def\ps@pprintTitle{%
  \let\@oddhead\@empty
  \let\@evenhead\@empty
  \def\@oddfoot{\parbox{\textwidth}{\centering\footnotesize
    This is a preprint of a manuscript under review at Measurement}}%
  \let\@evenfoot\@oddfoot
}
\makeatother
\begin{document}
\begin{frontmatter}
\title{SRCE: Sensor-Relative Context Encoding for Ultra-Sparse LiDAR Object Detection}
\author[a,b]{Xin Zhao}
\ead{zhaoxin24@mails.tsinghua.edu.cn}
\author[a,b]{Kun Jiang}
\ead{jiangkun@tsinghua.edu.cn}
\author[a,b]{Mengmeng Yang}
\ead{yangmm_qh@tsinghua.edu.cn}
\author[a,b]{Diange Yang\corref{cor1}}
\ead{ydg@mail.tsinghua.edu.cn}
\cortext[cor1]{Corresponding author.}
\address[a]{School of Vehicle and Mobility, Tsinghua University, Beijing, 100084, China}
\address[b]{State Key Laboratory of Intelligent Green Vehicle and Mobility, Beijing, 100084, China}
\begin{abstract}
Reliable detection of distant obstacles is essential for autonomous driving, as it enables timely hazard assessment and motion planning. However, limited spatial sampling at long range and partial occlusion can leave road users represented by only a few LiDAR returns, making them difficult to distinguish from surrounding clutter. We propose Sensor-Relative Context Encoding (SRCE), which organizes surrounding returns using the sensor origin and nearby observed surfaces as geometric references, encoding local support, inward--outward distributions, and relative height. A shared encoder and conditional residual fusion module integrate this context into detection features at distant, sparsely sampled locations, complementing the limited geometry of the target itself. In a matched-budget ten-class nuScenes experiment, SRCE increased correct car and pedestrian detections by 3.06\% and 10.98\%, respectively, over an advanced sparse baseline for targets at 40--50 m with one to five returns. Their false positives per frame decreased from 0.275 to 0.256 and from 0.565 to 0.518; ten-class sparse mean center-distance AP increased from 7.66\% to 8.07\%. Car and pedestrian detections also increase with fewer realized false positives across all five evaluated development-budget settings, showing that the improvement is not confined to a single operating point. Separate training and evaluation on Waymo road scenes and STF data containing adverse weather examined applicability across sensor configurations and environmental conditions, with improvements for some distant ultra-sparse targets. These findings show that explicitly representing the geometry of surrounding measurements can complement learned object features under sparse sampling, improving the use of available LiDAR observations for long-range perception.
\end{abstract}
\end{frontmatter}

\section{Introduction}
Automated vehicles must interpret their surroundings continuously and plan avoidance or braking before a hazard becomes imminent. For driverless trucks traveling at speed and robotaxis operating among pedestrians, perception range and reliability determine when information becomes available to downstream decision making. Perceptual uncertainty is therefore relevant to system-level safety \citep{zhao_entropy_2027}. LiDAR provides direct three-dimensional measurements for locating road users and obstacles \citep{gupta,nusc}. Accurate recognition of nearby, well-sampled objects alone does not meet the need for early response: distant objects must also be identified while their appearance remains indistinct. These observations are often the least complete precisely when early information would be most useful.

As range increases, the spatial separation between neighboring LiDAR beams grows. Occlusion and object orientation further restrict the visible surface, sometimes leaving only a few returns \citep{rangeconv,density}. Such sparsity is not confined to physically small objects; a distant or partly occluded vehicle may also contribute only several points. Its outline then becomes difficult to recover, and target returns can resemble scattered background measurements. Lowering the confidence threshold may recover weak targets while introducing additional false obstacles. The detection problem is consequently to make better use of limited observations while controlling false positives, rather than to increase sensitivity alone.

Existing work addresses incomplete observations through additional information and stronger representations. Temporal models combine measurements across frames \citep{mppnet}, while sensor-fusion methods introduce image cues \citep{transfusion}. Sparse feature propagation, sampling optimization, and detector design improve the use of available point clouds \citep{ref2,ref3,ref5,wsssd}. A single scan may also contain physical measurements beyond position: \citet{zhao_fmcw_2026} use FMCW LiDAR radial velocity for short-horizon predictive object detection. These approaches compensate for incomplete observations or strengthen feature representations. For sparsely sampled targets, the direction of neighboring returns relative to the sensor and their height relative to nearby surfaces provide further geometric information. These relationships can be encoded explicitly alongside the features learned through neighborhood aggregation.

Even when too few returns remain to resolve an object's shape, their measured positions retain geometric relationships to the sensor and surrounding observations. The sensor origin defines inward and outward directions at each location, while a nearby observed surface provides a local height reference. Two cells with similar ranges and identical point counts can therefore differ in their radial support and relative height. Sensor-Relative Context Encoding (SRCE) represents these differences in a common sensor frame and maps the resulting descriptors into detector features through a shared encoder. Range and cell-count conditions select where the measured residual enters before sparse feature diffusion. This lets the detector use directional and surface relationships when local shape is weak, using only the current scan.

We evaluate this design on nuScenes \citep{nusc} through a matched-budget ten-class comparison, reporting correct detections, realized false positives, and average precision for distant targets with few returns. A parameter-matched input control distinguishes measured context from an added trainable branch, and descriptor ablations examine individual components. Separate Waymo \citep{waymo} and STF \citep{stf} experiments extend the evaluation to different sensor configurations and environmental conditions. Under the principal nuScenes protocol, SRCE improves distant ultra-sparse car and pedestrian detection while reducing their false positives; additional experiments identify benefits and trade-offs under other conditions.

The contributions are as follows:
\begin{enumerate}
\item We introduce a measurement-informed context representation for ultra-sparse LiDAR detection. It organizes neighboring returns by their direction relative to the sensor and their height relative to a local observed surface, preserving geometric relationships that remain available when object shape is poorly sampled.
\item We develop a shared context encoder and conditional residual fusion module. The network separates a common learned response from the measurement-dependent residual and injects the latter at range- and count-selected sites before feature diffusion.
\item We evaluate the method on nuScenes, Waymo, and STF, covering road scenes, adverse weather, and different LiDAR configurations. Detection and false-positive measurements, together with descriptor ablations and equal-capacity controls, characterize both practical performance and the contribution of measured context.
\end{enumerate}

\section{Related work}
\subsection{Feature representation and propagation in sparse 3D detection}
Point clouds contain irregularly distributed samples, so a detector must first convert them into features suitable for classification and localization. PointNet and PointNet++ learn from point sets and hierarchical metric neighborhoods \citep{pointnet,pointnet2}; PointRCNN builds proposals from point-level features \citep{pointrcnn}. VoxelNet aggregates measurements within spatial cells, while pillar and voxel-based extensions improve efficiency and localization \citep{voxelnet,pillars,voxelrcnn,pillarnext}. These designs establish complementary ways to encode local returns.

At larger spatial extents, dense feature maps spend substantial computation on empty locations. Fully sparse architectures reduce this cost, but must predict boxes whose centers may have no measured return. Center-based prediction \citep{ref1}, sparse instance representations \citep{fsd,fsd2}, and sparse feature diffusion address different aspects of that mismatch. VoxelNeXt predicts directly from sparse voxel features \citep{ref2}; SAFDNet adaptively diffuses features toward potential object centers \citep{ref3}; FSHNet combines SlotFormer interactions, sparse upsampling, and dynamic label assignment \citep{ref5}. Alongside these architectural developments, EAMA-Pillars addresses sparse features and incomplete geometry in small-object detection through attention mechanisms and edge-aware feature enhancement \citep{eama_pillars}. Sparse attention designs such as SST, DSVT, and FlatFormer focus on efficient interactions among spatially dispersed features \citep{sst,ref4,flat}.

These advances improve how information reaches a prediction site. For an object represented by only a few returns, however, the propagated feature may still lack discriminative geometry. SRCE addresses the composition of that feature by exposing sensor-relative relationships before propagation, allowing subsequent interactions to use both local returns and their measured context.

\subsection{Range-dependent sparsity and observation compensation}
As LiDAR sampling becomes coarser with distance, a fixed spatial neighborhood can contain substantially different amounts of evidence at different ranges. Range-conditioned dilation adapts the receptive field to this variation \citep{rangeconv}, while range-based density optimization adjusts the distribution of input points \citep{density}. WS-SSD addresses information loss during sampling by improving foreground retention \citep{wsssd}. Limited observations also arise in low-channel sensing and under occlusion, where the visible points may provide an incomplete description of a vehicle. For roadside LiDAR, \citet{lin_roadside} combine L-shape fitting and feature-based classification with reference-point updates and tracking to handle partially occluded vehicles. Their work illustrates the practical difficulty of estimating vehicle geometry and motion from incomplete observations.

When the current scan provides insufficient target evidence, temporal and multisensor methods draw on complementary observations. MPPNet uses proxy points to organize object features across frames, combining within-frame encoding with temporal aggregation \citep{mppnet}. Camera information provides a different source of evidence: TransFusion incorporates image features through object queries \citep{transfusion}, while DenseSphere combines spherical-coordinate interpolation with multimodal detection for sparse point clouds \citep{denseSphere}. These methods supplement LiDAR observations with information from other times or sensing modalities.

Sensor measurements can also supplement geometry within one scan. The FMCW predictive detector of \citet{zhao_fmcw_2026} uses instantaneous radial velocity to construct virtual future points and estimate future boxes. SRCE instead addresses current-frame detection from geometric returns. It retains directional and surface relationships within the available scan, without requiring velocity measurements, historical scans, or an additional sensor.

\subsection{Sensor-relative geometry and road-scene context}
Context can enter a detector through learned neighborhoods, scene priors, or explicit geometric references. PV-RCNN aggregates point and voxel features around proposals \citep{pvrcnn}, making surrounding observations available for refinement. Map-aware approaches introduce a different source of structure: HDNET exploits high-definition maps \citep{hdnet}, and BEVMap studies map-aware BEV representations \citep{bevmap}. Such priors describe scene organization beyond the current returns, but depend on the availability and alignment of map information.

A surface reference can also be estimated from the scan itself. Patchwork partitions the scene into concentric zones and estimates region-wise ground likelihood \citep{patchwork}. Although ground segmentation and object detection are different tasks, this work illustrates why vertical position should be interpreted relative to local surface conditions. An estimated ground surface carries a semantic and geometric interpretation; a nearby low observed surface provides a more limited reference. SRCE uses the latter, avoiding a requirement for ground labels while retaining local vertical relationships.

\subsection{Positioning of this work}
SRCE separates the organization of measurements from learning their task relevance. When a distant target leaves only a few returns, its contour may be unresolved, but the sensor still defines an observation direction. Neighboring returns at two sites of similar range and count can concentrate on opposite radial sides. SRCE preserves this difference through inward and outward statistics and describes height relative to a nearby observed surface. Fixed range and cell-count conditions restrict measurement-dependent corrections to selected sites. Within this representation, the encoder learns which relationships support detection. The physical reference does not prescribe an object category or reconstruct an unseen surface.

\section{Methodology}
\subsection{Overview}
SRCE represents sparsely sampled targets through their relationships with the sensor and surrounding measurements. It uses the sensor origin as a common geometric reference to describe the amount of neighboring support, its inward--outward distribution, and height differences relative to a nearby observed surface. A shared encoder maps these descriptors into the detection feature space, where they are fused with backbone features under fixed range and cell-count conditions.

The reference is shared across the scan, while the measurements remain local. At different query locations, the inward and outward directions change with the location relative to the sensor. This common rule preserves observation-dependent structure without imposing a uniform semantic description on the whole scene.
\begin{figure}[htbp]\centering
\includegraphics[width=\linewidth]{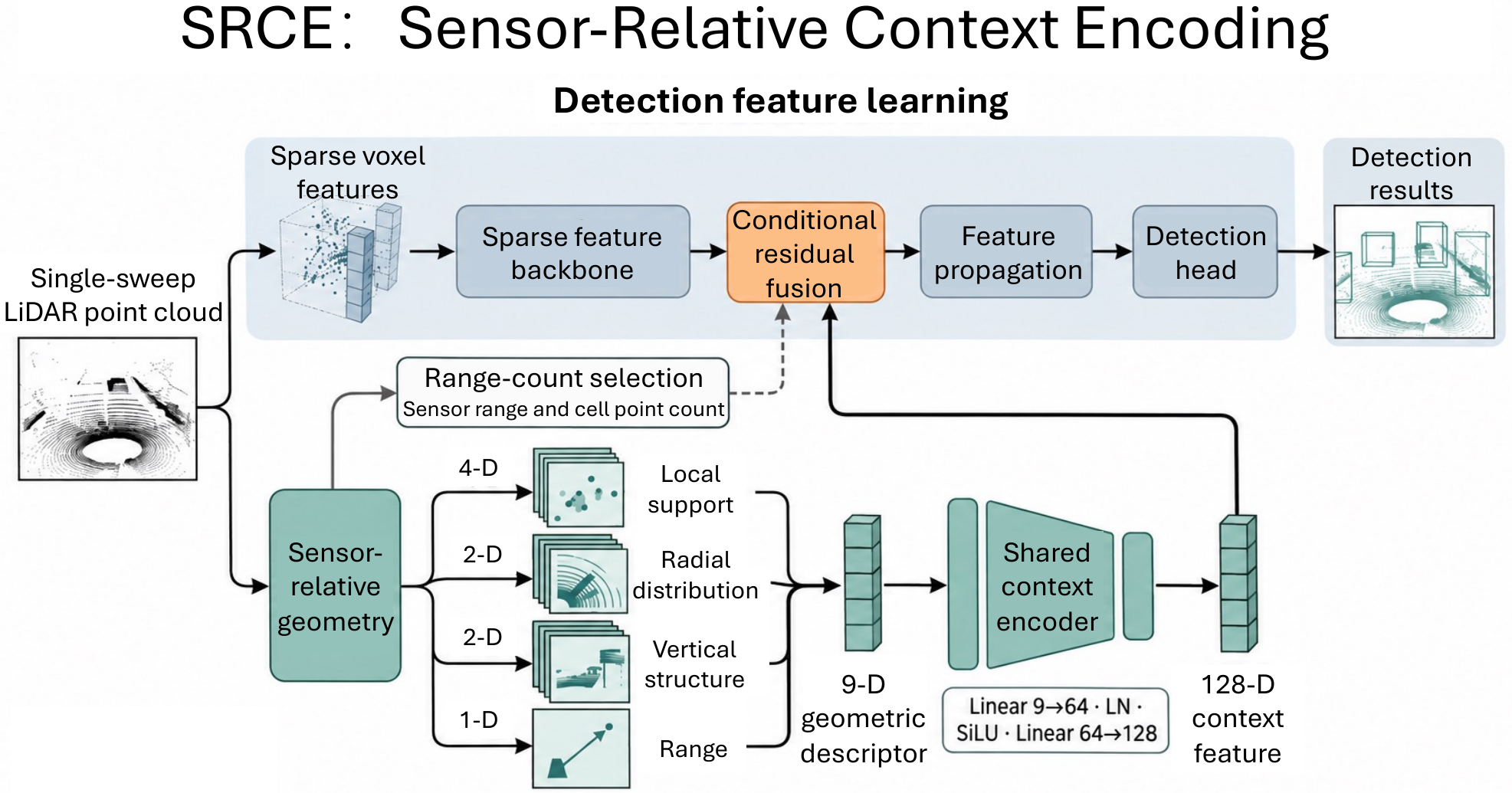}
\caption{Overall architecture of SRCE. The conventional point-cloud feature path is complemented by a sensor-relative context branch. Measured descriptors are encoded and fused at corresponding sites before downstream detection. The added branch is distinguished from the generic detector path.}\label{fig:pipeline}
\end{figure}
The conventional branch describes the target and scene through learned point-cloud features. The added branch constructs geometric measurements directly from the input and maps them into the same feature space. Figure~\ref{fig:pipeline} places these paths within the overall architecture; the following sections develop the measurement basis, descriptor construction, and fusion operation.

\subsection{Measurement basis of ultra-sparse observations}
\subsubsection{Range-dependent sampling and incomplete geometry}
For locally fixed angular spacing, the transverse separation between neighboring beams at range $r$ is approximately
\begin{equation}\Delta s\approx r\Delta\theta,\end{equation}
where $\Delta\theta$ is the beam-angle interval. An equally sized surface therefore tends to intercept fewer beams as range increases. For a fixed visible projected patch, an idealized count relationship is
\begin{equation}N\propto\frac{A_{\mathrm{proj}}}{r^2\Delta\theta\Delta\phi}.\end{equation}
This approximation explains a sampling trend rather than predicting the exact return count. Visibility, reflectance, object orientation, and scan pattern also affect the observed samples. Range-dependent processing methods exploit related changes in sampling scale \citep{rangeconv}.
\begin{figure}[htbp]\centering
\includegraphics[width=\linewidth]{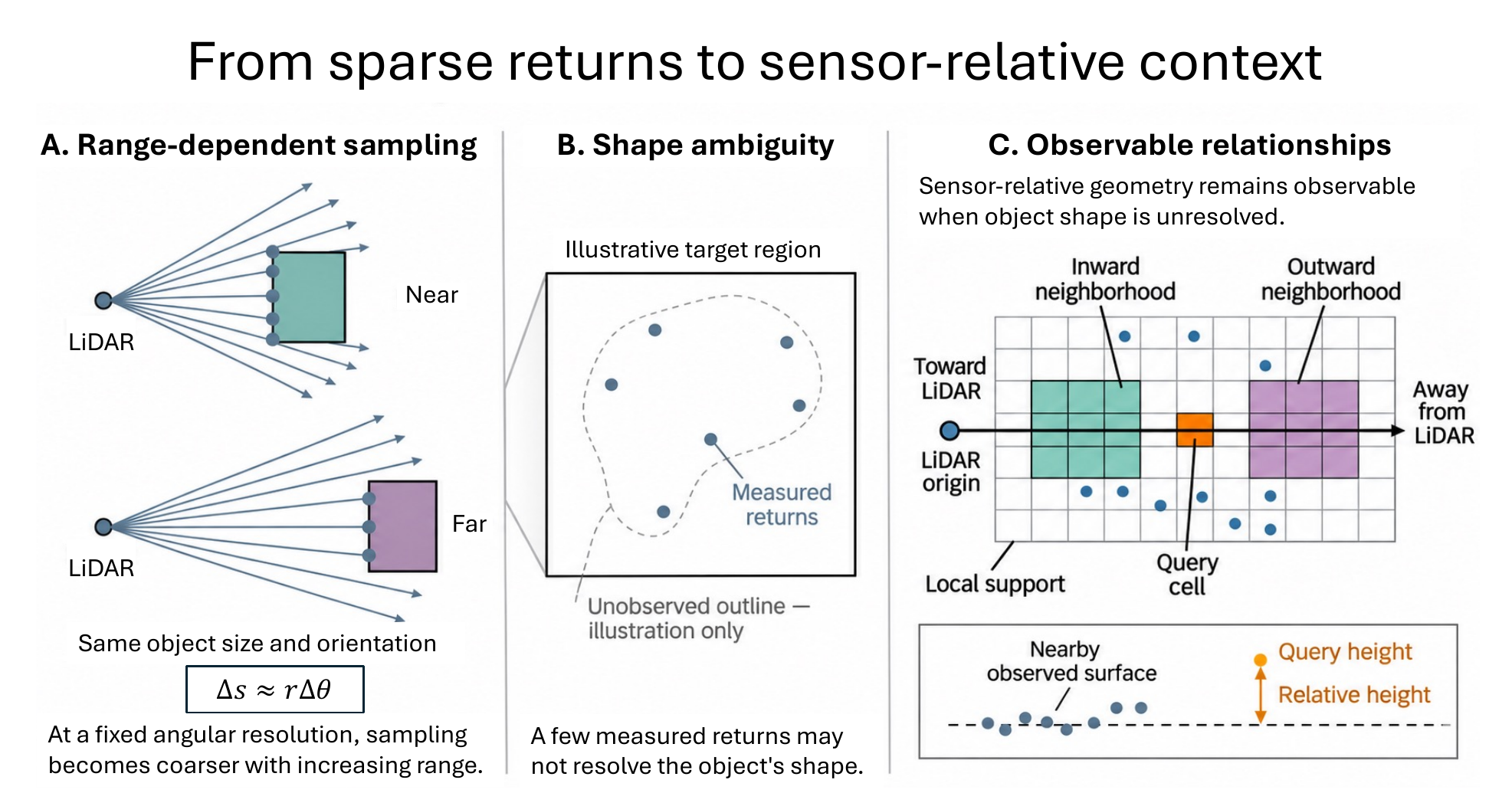}
\caption{Measurement motivation. Range-dependent beam spacing reduces surface samples; a few returns permit ambiguous shape interpretations. Sensor direction, surrounding support, and local vertical relationships remain observable. Any unobserved outline in the illustration is schematic, not a reconstructed output.}\label{fig:principle}
\end{figure}
Figure~\ref{fig:principle} illustrates how reduced surface sampling limits the geometric evidence available from the target itself. The retained returns still have measured positions relative to the sensor and surrounding observations. SRCE uses these positions to describe directional support and local height relationships, supplementing the target representation without reconstructing its missing surface.

\subsubsection{Context distinguishability in the sensor frame}
Range and point count do not describe the spatial arrangement of neighboring measurements. Let $\mathbf x_i$ be the horizontal center of query cell $i$. Its outward radial direction is $\mathbf u_i=\mathbf x_i/\|\mathbf x_i\|$, with $-\mathbf u_i$ pointing toward the sensor. Organizing support along these directions preserves which side supplies the surrounding measurements. The network learns their relevance to object identity and location from detection supervision.

\subsection{Sensor-relative context representation}
\subsubsection{Local support and radial distribution}
Local support describes how measurements are distributed within and around a query cell, including whether its few returns lie in an isolated or more densely sampled neighborhood. Returns are assigned to a BEV grid at the backbone feature stride. For each cell, we compute count $n_i$, mean height $\mu_i$, and height standard deviation $\sigma_i$. Let $N_{3,i}$ and $N_{9,i}$ denote point sums in centered $3\times3$ and $9\times9$ windows, and $O_{3,i}$ the occupied-cell fraction in the smaller window. The outer support is $\max(N_{9,i}-N_{3,i},0)$.

The radial windows use the stabilized range $\bar r_i=\max(\|\mathbf x_i\|,1\,\mathrm m)$ and grid offset
\begin{equation}\mathbf o_i=\operatorname{round}(3\mathbf x_i/\bar r_i).\end{equation}
Sampling the $3\times3$ point-sum map at offsets $-\mathbf o_i$ and $+\mathbf o_i$ gives $N_{\mathrm{in},i}$ and $N_{\mathrm{out},i}$. Grid indices are clamped at boundaries. Window dimensions are specified in cells; their metric extent follows the voxel size and feature stride.
\begin{figure}[htbp]\centering
\includegraphics[width=\linewidth]{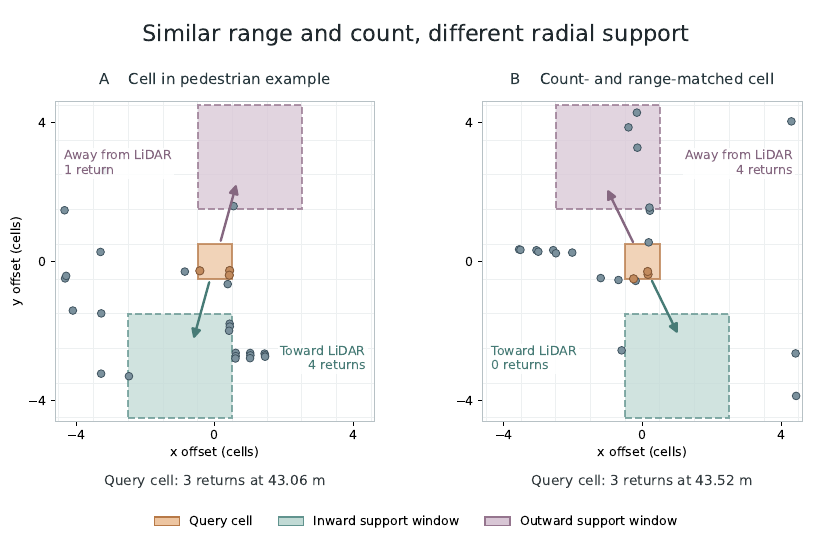}
\caption{Measured radial context at two sites with similar range and equal count. Both query cells contain three returns; their inward/outward counts are 4/1 and 0/4. Teal and purple windows indicate inward and outward support, and arrows show the continuous sensor-relative directions. B is selected by range matching among equal-count cells with disjoint neighborhoods; it is not assigned a semantic label.}\label{fig:matchedcells}
\end{figure}
The cells in Fig.~\ref{fig:matchedcells} lie at 43.06 and 43.52 m. Their equal counts and similar ranges conceal a different radial organization, which the directional statistics retain. These neighboring observations provide an additional description at sites where the target's own geometry is incomplete.

\subsubsection{Vertical geometry relative to local surfaces}
Radial distributions describe horizontal organization, while the relationship between road objects and nearby supporting surfaces provides vertical information. After sparse sampling removes much of an outline, the height difference between remaining returns and a local surface can still help describe spatial structure. SRCE uses the minimum mean height among nonempty cells in the $9\times9$ neighborhood:
\begin{equation}h_i=\mu_i-\min_{j\in\mathcal N_9(i),\,n_j>0}\mu_j.\label{eq:height}\end{equation}
Empty queried cells receive zero relative height; empty-cell heights are represented by a sentinel of 20 before minimum pooling. This is a low observed-surface reference, not an estimated ground plane. Its reliability depends on visibility, surface variation, and local sampling. For a fixed nonempty neighborhood, a common height translation cancels in Eq.~\ref{eq:height}; changes to cropping or occupancy can still change the full representation.

The descriptor groups the observations by their geometric role:
\begin{equation}
\mathbf e_i=\mathcal N\!\left(\mathbf s_i\oplus\mathbf d_i\oplus\mathbf v_i\oplus\bar r_i\right)\in\mathbb R^9.
\label{eq:descriptor}
\end{equation}
Here, $\oplus$ denotes concatenation and $\mathcal N$ applies fixed component-wise normalization. The four-dimensional support vector $\mathbf s_i$ contains the cell count, inner-neighborhood count, outer-neighborhood count, and occupied-cell fraction. The two-dimensional radial vector $\mathbf d_i$ preserves inward and outward support separately. The two-dimensional vertical vector $\mathbf v_i$ contains relative height and height standard deviation. Range supplies the final component, allowing the encoder to interpret local structure in relation to sampling distance.

Count components use logarithmic scaling: $\log(1+x)$ is divided by 4, 5, and 6 for the cell, inner, and outer counts, respectively, and by 5 for each radial count. The occupied-cell fraction is retained directly. Relative height, height standard deviation, and range are clipped to $[0,4]$ m, $[0,3]$ m, and $[0,75]$ m, respectively, and divided by their upper bounds. These operations bound the input scales while preserving the distinction between support, direction, and vertical geometry.

\subsection{Context encoding and conditional residual fusion}
\subsubsection{Learned context encoding}
A lightweight encoder maps the descriptor into the detection feature space:
\begin{equation}E(\mathbf e_i)=W_2\sigma\big(\operatorname{LN}(W_1\mathbf e_i+\mathbf b_1)\big)+\mathbf b_2.\end{equation}
It comprises Linear$(9,64)$, LayerNorm$(64)$, SiLU, and Linear$(64,128)$, adding 9,088 trainable parameters. The last linear layer is initialized to zero, so the residual initially vanishes. Encoder construction preserves the random-number-generator state to avoid altering subsequent detection-head initialization.
\begin{figure}[htbp]\centering
\includegraphics[width=\linewidth]{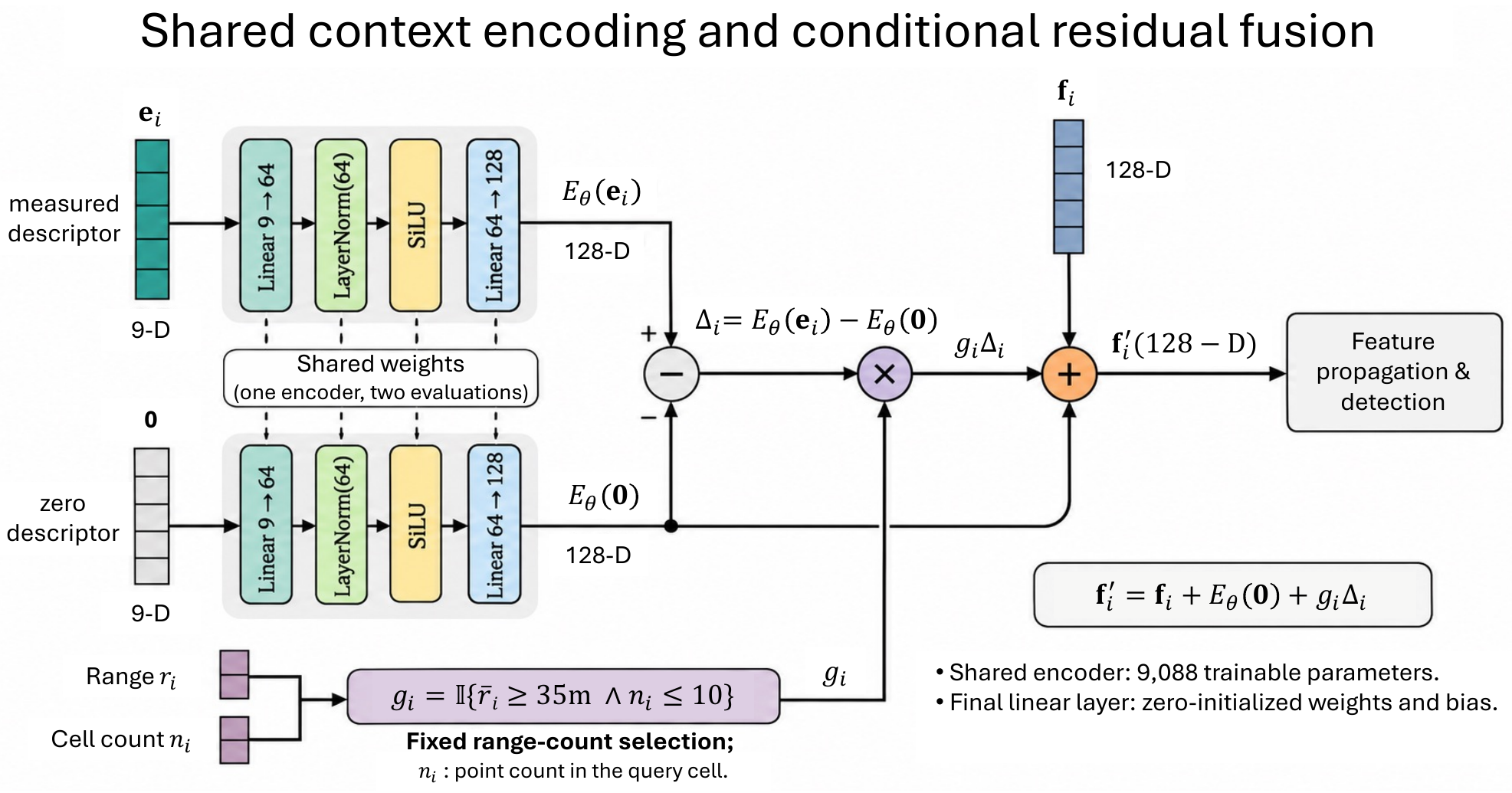}
\caption{Tensor-level structure of the added module. The nine measurements pass through a shared $9\rightarrow64\rightarrow128$ encoder. The measured and zero-input responses form a conditional residual, which is added to the incoming detection feature. The encoder weights are shared between the two inputs.}\label{fig:encoder}
\end{figure}

\subsubsection{Fusion conditioned on range and sampling sparsity}
The fusion rule targets locations where distance and low cell occupancy indicate sparse sampling. A fixed condition based on range and observed cell count selects where the encoded measurements contribute an input-dependent residual; the shared zero-input response is retained at all queried sites:
\begin{align}
g_i&=\ind\{\bar r_i\geq35\,\mathrm m\ \land\ n_i\leq10\},\\
\mathbf f'_i&=\mathbf f_i+E(\mathbf0)+g_i[E(\mathbf e_i)-E(\mathbf0)].\label{eq:fusion}
\end{align}
The two encoder evaluations share weights. Their difference describes the change induced by the measured input relative to zero input. For $g_i=1$, the result is $\mathbf f_i+E(\mathbf e_i)$; for $g_i=0$, it is $\mathbf f_i+E(\mathbf0)$. The fixed condition selects where observation-dependent changes are injected while retaining a shared learned response elsewhere. Cell count is available at inference and differs from the target-box count used for evaluation.

\subsubsection{Joint learning with detection}
The fused features continue through classification and box prediction, and the encoder is optimized by the existing detection loss. No class label is assigned to a radial pattern, and no additional physical reconstruction loss is introduced. Measurement geometry gives the descriptor a spatial interpretation; detection supervision learns its relevance to classification and localization. Ultra-sparse recognition can consequently use both the remaining target returns and the structure of surrounding observations.

\section{Experiments and results}
\subsection{Experimental setup}
The experiments assess whether sensor-relative context improves the recognition of distant targets with few measured returns while controlling false positives. The principal ten-class comparison on nuScenes evaluates detection counts and average precision, with realized false-positive rates reported at thresholds calibrated on development data. Separate training and evaluation on Waymo and STF examine the same module under different sensor configurations and environmental conditions.
\begin{table}[htbp]\centering\small
\caption{Dataset-specific training and evaluation. Counts are train/development/evaluation frames in the split manifests. Effective training counts after valid-target filtering are 28,426 for Waymo and 7,707 for STF. All principal runs use single-sweep inputs, five epochs, batch size eight, and seed 666.}\label{tab:setup}
\begin{tabular}{llll}\toprule
Dataset & Manifest frames & Classes & Coverage\\\midrule
nuScenes & 17,978/5,239/4,913 & Ten & BEV crop\\
Waymo & 28,845/3,035/8,069 & Vehicle, pedestrian & Converted LiDAR\\
STF & 8,989/2,257/1,745 & Car, pedestrian & Camera-left FOV\\\bottomrule
\end{tabular}\end{table}
Waymo uses every fifth frame in the available converted sequences and a deterministic hash assigning 10\% of training sequences to development. Points combine top-LiDAR data and first returns from four side LiDARs. Invalid and no-label-zone points are filtered, counts are recomputed, and predictions containing observed no-label-zone points are ignored by a custom rule. Native Vehicle labels are broader than nuScenes cars. STF uses the strongest-return cache and the camera-left annotation field of view; points and box centers are restricted accordingly. These choices define the evaluated populations and differ from the official benchmark protocols.

\subsubsection{Ultra-sparse targets and evaluation metrics}
An ultra-sparse target contains one to five retained returns inside its annotated box. The primary interval is $40\leq r<50$ m. Target count is used only for evaluation; the cell count in Eq.~\ref{eq:fusion} is computed directly from the input. Secondary ranges are 0--50 m and the input-covered area beyond 40 m. The horizontal crop is $|x|,|y|<51.2$ m, so coverage is not omnidirectional beyond 51.2 m.

Within each class, predictions are sorted by confidence and matched greedily one-to-one at 3D IoU thresholds of 0.5 and 0.7. Valid targets contain at least one retained return. Matches to valid out-of-scope targets are ignored, while unmatched predictions within the spatial scope count as false positives. TP counts are partitioned by target return count; FP counts cover the specified class and spatial scope because an unmatched prediction has no true target count.

Thresholds are selected on development data for each method, class, scope, and IoU under a nominal FP budget, respecting score ties, and then frozen. The principal budget is 0.25 FP per class per development frame; additional budgets are 0.5, 1, 2.5, and 5. Realized evaluation FP/frame is reported alongside TP. Different scope thresholds are calibrated separately, so TP counts across spatial scopes need not be nested.

Custom center-distance AP averages matching at 0.5, 1, 2, and 4 m. For sparse AP, matches to valid dense or out-of-scope targets are ignored and unmatched predictions remain FP. Precision is linearly interpolated at 101 recall positions with right extrapolation zero; $\max(p-0.1,0)/0.9$ is averaged over indices 11--100 and then over matching distances. The ten-class mean averages the class APs. These sparse-subset scores are distinct from official nuScenes mAP/NDS and Waymo AP/APH.

\subsubsection{Compared methods and implementation}
We compare CenterPoint, VoxelNeXt, SAFDNet, an adapted DSVT, and FSHNet \citep{ref1,ref2,ref3,ref4,ref5}. SRCE is inserted before sparse feature diffusion in the FSHNet backbone; the downstream detector and detection loss are retained. Velocity-regression weights are zero in the two-class cross-dataset configurations. The common five-epoch budget and evaluation subset permit comparison under limited training. The principal configurations each use one seed. The nuScenes holdout and STF recordings have prior research exposure; thresholds and reported epoch checkpoints are not selected using their current results.

\subsection{Multimethod comparison on nuScenes}
\subsubsection{Ten-class ultra-sparse detection}
Table~\ref{tab:evidence1} compares detectors on the 40--50 m, one-to-five-return subset. SRCE achieves a ten-class sparse mean AP of 8.0683\%, compared with 7.6607\% for FSHNet, a difference of 0.4076 percentage points. SAFDNet achieves 6.7597\%, followed by adapted DSVT, CenterPoint, and VoxelNeXt.
\begin{table}[htbp]\centering\small
\caption{Six detectors on 4,913 nuScenes holdout frames. Mean AP is the custom ten-class sparse center-distance score. Bold: best displayed value for each metric (more TP or AP; fewer FP).}\label{tab:evidence1}
\setlength{\tabcolsep}{4pt}\resizebox{\ifdim\width>\linewidth\linewidth\else\width\fi}{!}{\begin{tabular}{lrrrr}\toprule
Detector & Car: TP / FP per frame & Ped.: TP / FP per frame & Mean AP (\%) & Total FP/frame \\\midrule
CenterPoint & 232 / 0.2699 & 175 / 0.3576 & 2.5543 & 2.8952 \\
VoxelNeXt & 168 / 0.2534 & 215 / 0.3987 & 2.4596 & 2.8054 \\
SAFDNet & 765 / 0.2717 & 418 / 0.5298 & 6.7597 & 2.8217 \\
DSVT adaptation & 278 / \textbf{0.2516} & 237 / \textbf{0.3387} & 3.0596 & 2.8522 \\
FSHNet & 816 / 0.2748 & 428 / 0.5652 & 7.6607 & \textbf{2.4146} \\
\rowcolor{gray!10}SRCE & \textbf{841} / 0.2559 & \textbf{475} / 0.5184 & \textbf{8.0683} & 2.8852 \\
\bottomrule\end{tabular}}\end{table}

At the principal operating point, car TP increases from 816 to 841 (+3.06\%) while FP/frame decreases from 0.2748 to 0.2559. Pedestrian TP increases from 428 to 475 (+10.98\%), with FP/frame decreasing from 0.5652 to 0.5184. Both classes therefore gain detections at fewer realized false positives.

The ranking metrics reveal a class difference. Pedestrian sparse AP rises from 37.9301\% to 40.0240\%, whereas car sparse AP changes from 28.6412\% to 28.5320\%. A favorable car operating point does not extend to an AP improvement across the confidence range. Total ten-class FP/frame also rises from 2.4146 to 2.8852, reflecting changes in other classes.

\subsubsection{Detection performance across operating points}
\begin{figure}[htbp]\centering
\includegraphics[width=\linewidth]{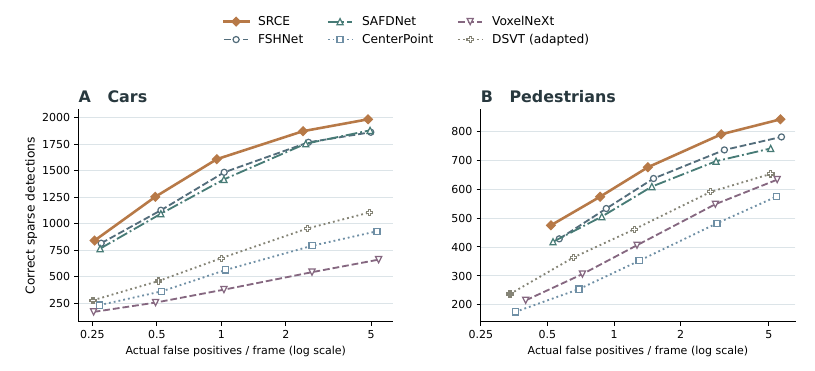}
\caption{Six detectors at five measured operating points. The horizontal axis is realized class FP/frame on a logarithmic scale; the vertical axis is correctly detected sparse targets at 40--50 m, using 3D IoU $\geq0.5$. Thresholds are calibrated on development data.}\label{fig:operatingpoints}
\end{figure}

We next examine whether the car and pedestrian gains persist beyond the primary operating point. Figure~\ref{fig:operatingpoints} compares six detectors across five thresholds calibrated using different development-set false-positive budgets, plotting sparse detections against the realized evaluation false-positive rate.
Relative to FSHNet, SRCE detects more cars and pedestrians with fewer realized false positives at all five corresponding development-budget settings. At a development budget of 1.0 FP/frame, car detections increase from 1,485 to 1,609 and pedestrian detections from 637 to 676. Thus, the additional detections are not accompanied by a higher false-positive rate at these evaluated operating points. This pattern extends beyond the principal setting, as detailed in \ref{app:budgets}.

\subsubsection{Classwise differences}
\begin{figure}[htbp]\centering
\includegraphics[width=\linewidth]{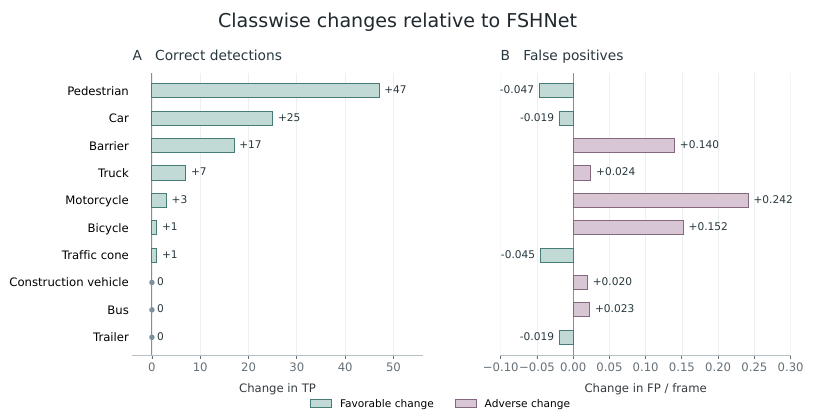}
\caption{SRCE relative to FSHNet at the frozen primary operating point. Left: change in correct detections of 40--50 m targets with one to five returns. Right: change in realized class FP/frame. Favorable and adverse changes are both shown.}\label{fig:classchanges}
\end{figure}

Figure~\ref{fig:classchanges} separates the change in correct sparse detections from the change in classwise false positives. Sparse truck TP increases from 6 to 13 and barrier TP from 0 to 17. Motorcycle and bicycle gains are smaller in absolute count and should be read with their sample sizes.
\begin{table}[htbp]\centering\small
\caption{Detections at 40--50 m on nuScenes, at the same frozen thresholds within each method (3D IoU 0.5). GT counts annotated instances; all valid targets have at least one return. Bold marks the larger number of matches within each pair.}\label{tab:evidence2}
\begin{tabular}{lrrG@{\hspace{1.3em}}rrG}\toprule
& \multicolumn{3}{c}{All valid targets} & \multicolumn{3}{c}{Targets with 1--5 returns} \\
\cmidrule(lr){2-4}\cmidrule(lr){5-7}Class & GT & FSHNet & SRCE & GT & FSHNet & SRCE \\\midrule
car & 7006 & 1465 & \textbf{1601} & 5376 & 816 & \textbf{841} \\
truck & 1329 & 157 & \textbf{207} & 525 & 6 & \textbf{13} \\
construction veh. & 246 & \textbf{8} & 3 & 99 & 0 & 0 \\
bus & 235 & 25 & \textbf{47} & 30 & 0 & 0 \\
trailer & 122 & 16 & \textbf{22} & 31 & 0 & 0 \\
barrier & 1658 & 4 & \textbf{21} & 1291 & 0 & \textbf{17} \\
motorcycle & 94 & 0 & \textbf{3} & 94 & 0 & \textbf{3} \\
bicycle & 149 & 0 & \textbf{1} & 149 & 0 & \textbf{1} \\
pedestrian & 4288 & 430 & \textbf{476} & 4285 & 428 & \textbf{475} \\
traffic cone & 714 & 15 & \textbf{16} & 714 & 15 & \textbf{16} \\
\bottomrule\end{tabular}\end{table}

Table~\ref{tab:evidence2} distinguishes all valid targets from the sparse subset. Of 235 buses in the distance interval, only 30 have one to five returns. All-valid bus TP increases from 25 to 47, while both methods miss the sparse buses at this threshold. For pedestrians, 4,285 of 4,288 valid targets fall in the sparse group. Target size and sample composition therefore matter when interpreting zeros and classwise gains. Detailed class FP and AP values are provided in \ref{app:classes}.

\subsection{Effects of distance scope and localization criterion}
Table~\ref{tab:evidence4} extends the sparse-target comparison to 0--50 m and the covered region beyond 40 m. At IoU 0.5 in the latter region, car TP increases from 834 to 862 with FP/frame decreasing from 0.2782 to 0.2613. Pedestrian TP increases from 458 to 500 while FP/frame falls from 0.5947 to 0.5475, consistent with the principal distance interval.
\begin{table}[htbp]\centering\small
\caption{TP / actual FP per frame at 3D IoU 0.5 and 0.7. Each range and IoU has its own development threshold. Bold: best displayed value for each metric (more TP or AP; fewer FP).}\label{tab:evidence4}
\setlength{\tabcolsep}{4pt}\resizebox{\ifdim\width>\linewidth\linewidth\else\width\fi}{!}{\begin{tabular}{lrrGrG}\toprule
Range & Class & FSHNet (.5) & SRCE (.5) & FSHNet (.7) & SRCE (.7) \\\midrule
0--50 m & car & 901 / \textbf{0.2695} & \textbf{1137} / 0.3249 & 6 / \textbf{0.2434} & \textbf{7} / 0.2495 \\
0--50 m & pedestrian & \textbf{629} / 0.5821 & 542 / \textbf{0.5168} & 0 / 0.5032 & \textbf{1} / \textbf{0.4394} \\
40--50 m & car & 816 / 0.2748 & \textbf{841} / \textbf{0.2559} & 90 / \textbf{0.2738} & \textbf{115} / 0.2996 \\
40--50 m & pedestrian & 428 / 0.5652 & \textbf{475} / \textbf{0.5184} & 11 / 0.6037 & \textbf{22} / \textbf{0.5671} \\
covered $\geq$40 m & car & 834 / 0.2782 & \textbf{862} / \textbf{0.2613} & 93 / \textbf{0.2782} & \textbf{121} / 0.3000 \\
covered $\geq$40 m & pedestrian & 458 / 0.5947 & \textbf{500} / \textbf{0.5475} & 11 / 0.6328 & \textbf{25} / \textbf{0.5994} \\
\bottomrule\end{tabular}}\end{table}

Across 0--50 m, car TP increases from 901 to 1,137 but FP/frame also increases from 0.2695 to 0.3249. Pedestrians show fewer detections and fewer false positives. These wider-scope trade-offs support focusing the main claim on distant observations.

At IoU 0.7 and 40--50 m, car TP increases from 90 to 115, accompanied by higher FP/frame (0.2738 to 0.2996). Pedestrian TP increases from 11 to 22 while FP/frame decreases from 0.6037 to 0.5671. The stricter criterion therefore retains a favorable pedestrian operating point, whereas the car gain involves a false-positive trade-off.

\subsection{Contribution of the context module}
\subsubsection{Measured context and added parameterization}
The parameter-matched control retains the detector and encoder but replaces the descriptor by zero, giving $\mathbf f'_i=\mathbf f_i+E(\mathbf0)$ at every site. This response can remain nonzero after training because the encoder contains learned biases and normalization. Table~\ref{tab:control} compares the same branch with and without measured context.
\begin{table}[htbp]\centering\small
\caption{Parameter-matched encoder ablation at the primary threshold. Entries are sparse TP / actual FP per frame; AP is in percent. Bold: best displayed value for each metric (more TP or AP; fewer FP).}\label{tab:control}
\setlength{\tabcolsep}{4pt}\resizebox{\ifdim\width>\linewidth\linewidth\else\width\fi}{!}{\begin{tabular}{lrrGrG}\toprule
Dataset & Class & Without context & SRCE & AP (control) & AP (SRCE) \\\midrule
nuScenes & car & \textbf{917} / \textbf{0.2353} & 841 / 0.2559 & 28.5065 & \textbf{28.5320} \\
nuScenes & pedestrian & 466 / 0.5677 & \textbf{475} / \textbf{0.5184} & 36.9411 & \textbf{40.0240} \\
STF & car & 22 / \textbf{0.2378} & \textbf{23} / 0.2521 & \textbf{7.8768} & 6.8393 \\
STF & pedestrian & 5 / 0.2499 & \textbf{8} / \textbf{0.2441} & 18.6492 & \textbf{20.3496} \\
Waymo & car & \textbf{83} / \textbf{0.2922} & 73 / 0.3118 & \textbf{0.0822} & 0.0290 \\
Waymo & pedestrian & \textbf{43} / 0.1925 & 36 / \textbf{0.1918} & \textbf{0.6831} & 0.6721 \\
\bottomrule\end{tabular}}\end{table}

On nuScenes pedestrians, measured context increases TP from 466 to 475, reduces FP/frame from 0.5677 to 0.5184, and raises AP from 36.9411\% to 40.0240\%. Cars instead obtain more detections and fewer false positives with the constant-input control. Context contribution is thus class-dependent. The pedestrian result provides more direct support for measured geometry under this protocol, while the car gain over the original detector also involves the added branch.

\subsubsection{Descriptor ablations}
Descriptor ablations use a single-class configuration covering cars at 40--50 m with one to ten returns. Each variant is retrained after removing one descriptor group to examine its contribution to detection and localization.
\begin{table}[htbp]\centering\small
\caption{Historical retrained ablations: 40--50 m cars with one to ten returns, approximately 2.5 FP/frame on development data. AP (percent) covers all valid cars. Bold: column maximum.}\label{tab:evidence6}
\setlength{\tabcolsep}{4pt}\resizebox{\ifdim\width>\linewidth\linewidth\else\width\fi}{!}{\begin{tabular}{lrrr}\toprule
Descriptor set & TP (0.5) & TP (0.7) & All-valid car AP \\\midrule
\rowcolor{gray!10}SRCE (full) & \textbf{2446} & \textbf{503} & \textbf{36.4404} \\
No count & 2369 & 468 & 34.8716 \\
No radial & 2155 & 419 & 34.4896 \\
No neighborhood & 2331 & 417 & 34.1217 \\
No height & 2443 & 488 & 35.3824 \\
\bottomrule\end{tabular}}\end{table}

In Table~\ref{tab:evidence6}, removing radial features reduces TP at IoU 0.5 from 2,446 to 2,155 and TP at IoU 0.7 from 503 to 419. Removing neighborhood features reduces these values to 2,331 and 417. Removing height has little effect on the looser TP criterion (2,443), but reduces strict TP to 488 and all-valid car AP from 36.4404\% to 35.3824\%. Under this configuration, retaining the direction and extent of neighboring support benefits detection at both IoU thresholds, while the height descriptor contributes more clearly under the stricter localization criterion.

\subsubsection{Variation across training repetitions}
Supplementary single-class experiments examine sensitivity to training seed and data partition. Strict-IoU detection gains recur across the three seeds, whereas looser-IoU detection, AP, and the additional partition show mixed outcomes. \ref{app:seeds} reports all results and configuration differences; these runs are not repetitions of the principal ten-class experiment.

\subsection{Validation under different data conditions}
Waymo and STF models are trained on their respective data using the same module design and five-epoch budget. Table~\ref{tab:evidence3} compares their outcomes against FSHNet; the equal-capacity control remains in Table~\ref{tab:control}.
\begin{table}[htbp]\centering\small
\caption{Dataset-specific training. TP / realized class FP per frame and sparse AP (percent). Bold: best displayed value for each metric (more TP or AP; fewer FP).}\label{tab:evidence3}
\setlength{\tabcolsep}{4pt}\resizebox{\ifdim\width>\linewidth\linewidth\else\width\fi}{!}{\begin{tabular}{lrrrGrG}\toprule
Dataset & Class & Frames & FSHNet & SRCE & AP (base) & AP (SRCE) \\\midrule
STF & car & 1745 & 21 / 0.2573 & \textbf{23} / \textbf{0.2521} & \textbf{10.5408} & 6.8393 \\
STF & pedestrian & 1745 & 8 / \textbf{0.2355} & 8 / 0.2441 & 19.5366 & \textbf{20.3496} \\
Waymo & car & 8069 & 57 / \textbf{0.2928} & \textbf{73} / 0.3118 & 0.0000 & \textbf{0.0290} \\
Waymo & pedestrian & 8069 & 31 / 0.1951 & \textbf{36} / \textbf{0.1918} & 0.3910 & \textbf{0.6721} \\
\bottomrule\end{tabular}}\end{table}

\subsubsection{Waymo road scenes}
Waymo vehicle TP increases from 57 to 73, with FP/frame increasing from 0.2928 to 0.3118. Pedestrian TP increases from 31 to 36 while FP/frame decreases from 0.1951 to 0.1918. The pedestrian result shares the direction of the nuScenes operating-point improvement, whereas vehicles incur more false positives. At IoU 0.7, all three configurations detect zero one-to-five-return targets in both categories at their principal working points. Native category definitions and retained point coverage differ across datasets, so absolute AP values are not directly compared across them.

\subsubsection{STF adverse-weather scenes}
At the selected STF operating point, car TP increases from 21 to 23 while FP/frame decreases from 0.2573 to 0.2521. Pedestrian TP remains eight. Table~\ref{tab:evidence3} reports the corresponding false-positive rates and sparse AP for both classes. The operating-point and ranking results vary by class, indicating a more limited benefit than on nuScenes.

Weather-stratified results in \ref{app:weather} use the same frozen thresholds. Light fog with snow gives one versus three pedestrian matches, while snow-only performance declines for both classes. The rain group contains only four valid sparse vehicles and three pedestrians. These sample sizes limit weather-specific conclusions, and untagged recordings are not assumed to represent clear weather.

\subsection{Qualitative results and computational cost}
\subsubsection{Recorded detection examples}
Figure~\ref{fig:cases} shows a two-return car at 46.5 m, a two-return pedestrian at 42.8 m, and a one-return car at 46.9 m. The same viewpoint and scale are used for each method, with local views of the sparse returns.
\begin{figure}[p]\centering
\makebox[\linewidth][c]{\includegraphics[width=1.30\linewidth]{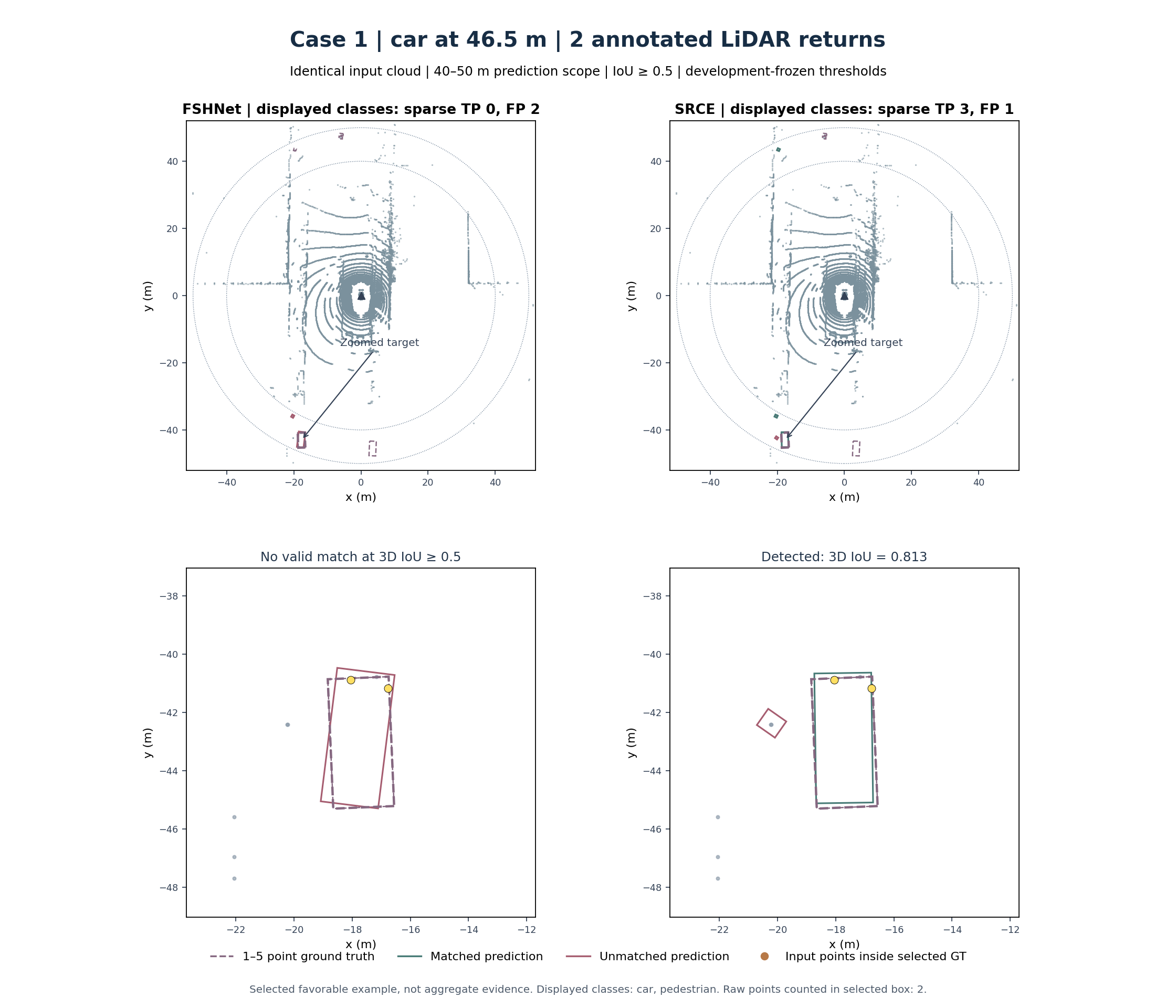}}
\caption{Recorded detection examples (1/3). A two-return car at 46.5 m. FSHNet and SRCE use identical input clouds and views. Counts refer to the displayed classes and distance scope. This is a post-hoc favorable selection.}\label{fig:cases}
\end{figure}
\begin{figure}[p]\ContinuedFloat\centering
\makebox[\linewidth][c]{\includegraphics[width=1.30\linewidth]{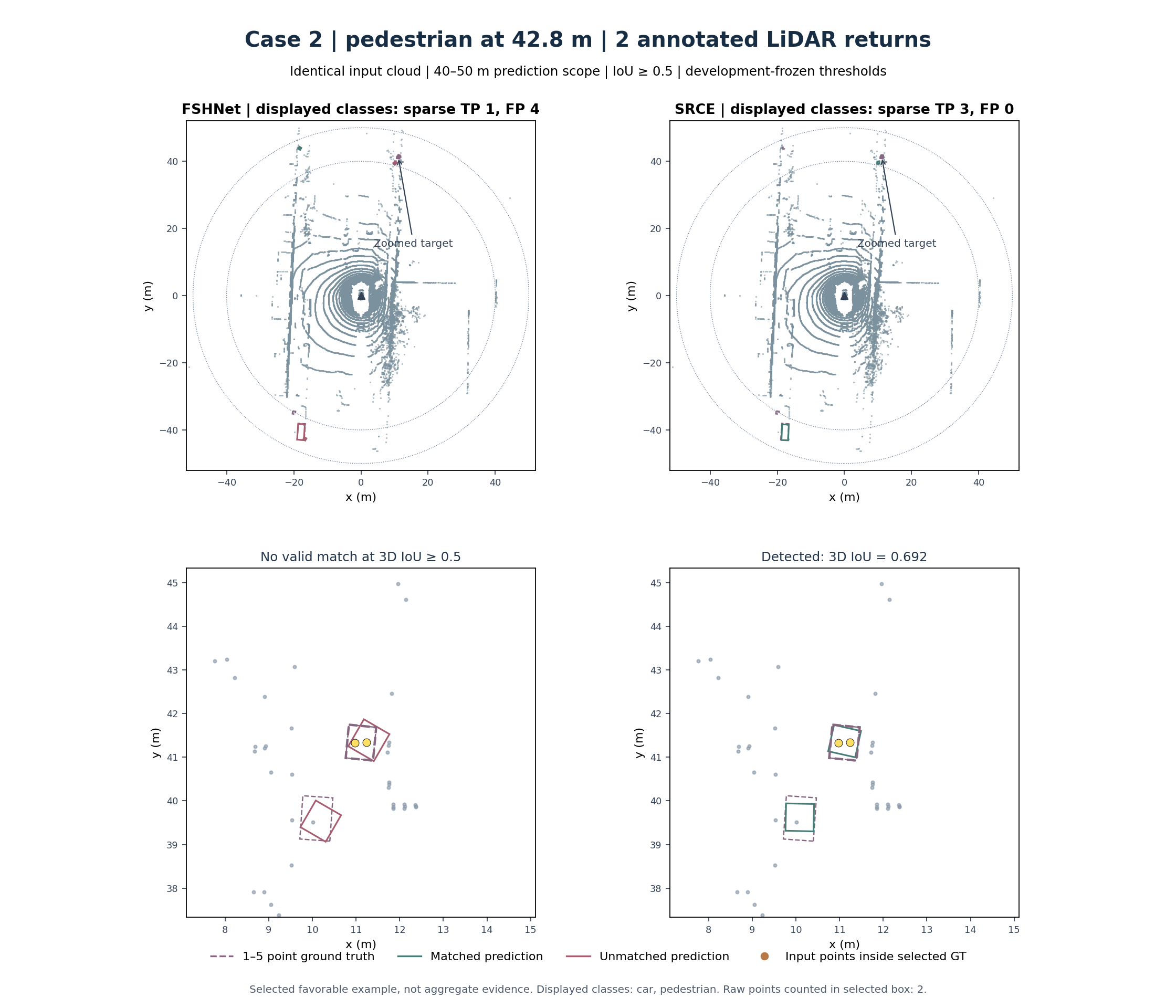}}
\caption{Recorded detection examples (2/3). A two-return pedestrian at 42.8 m. FSHNet and SRCE use identical input clouds and views. Counts refer to the displayed classes and distance scope. This is a post-hoc favorable selection.}
\end{figure}
\begin{figure}[p]\ContinuedFloat\centering
\makebox[\linewidth][c]{\includegraphics[width=1.30\linewidth]{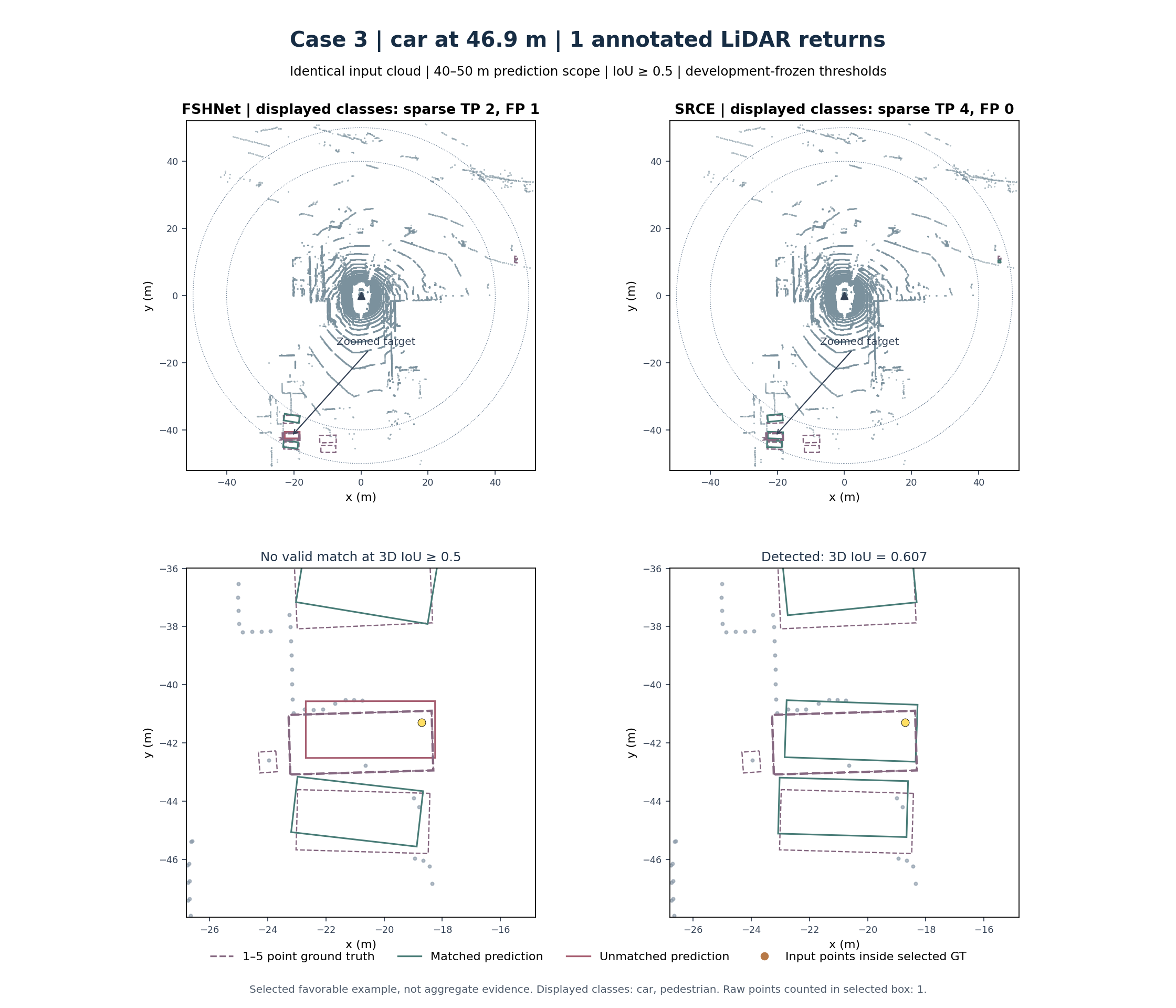}}
\caption{Recorded detection examples (3/3). A one-return car at 46.9 m. FSHNet and SRCE use identical input clouds and views. Counts refer to the displayed classes and distance scope. This is a post-hoc favorable selection.}
\end{figure}
In the pedestrian example, the returns do not form a clear outline, but neighboring observations remain available for encoding. Within the displayed scope, sparse TP changes from one to three while FP falls from four to zero. In the two-return car example, sparse TP changes from zero to three and FP from two to one. These selected scenes illustrate the combination of additional detections and reduced false positives seen in the aggregate results.

\subsubsection{Computational cost}
The context encoder adds 9,088 trainable parameters and requires no additional sensor or temporal input. Supplementary forward-time measurements for the single-class configuration are provided in \ref{app:timing}.
\FloatBarrier

\section{Discussion}
\subsection{Measurement geometry in ultra-sparse recognition}
When a distant object leaves only a few returns, a detector faces several possible geometric interpretations. The same points may come from a small part of an object or from other nearby structures. Once an outline is insufficient for recognition, neighboring returns and their relation to the sensor become useful supplementary evidence. Representation can consequently extend from the target's internal point arrangement to the observation structure at its location.

SRCE organizes context along this principle. Sensor position defines a radial direction at each query, and the local surface provides a vertical reference, allowing neighborhoods of similar density to be distinguished by direction and height. In the recorded example in Section~3, two cells share count and similar range but receive support from different radial sides. Separate statistics preserve a distinction that an aggregate neighborhood count does not expose.

The relevance of these descriptions is still learned by the detector. Concentration on the sensor-facing side does not directly identify a category, and relative height alone does not establish object existence. The encoder combines these relationships with detection features to learn their value in the observed scenes. Measurement geometry organizes the features; training establishes their relationship with classification and localization.

Sensor-relative geometry provides a common reference for organizing neighboring returns and describing their height relative to a local observed surface. Range and cell count determine where the observation-dependent residual is applied. The encoder learns how these quantities contribute to detection from neighborhoods that may contain both target and background returns. The resulting representation uses observable geometric relationships without requiring a model of reflectance or return formation.

\subsection{Class differences and effective context conditions}
Equal return counts can preserve very different amounts of geometry across categories. A few car returns may cover only one corner of a large surface, making their arrangement sensitive to orientation and occlusion. Pedestrians occupy less space and more readily become ultra-sparse at long range. In the main nuScenes interval, almost every valid pedestrian belongs to the one-to-five-return group, so performance on this subset largely determines distant pedestrian detection.

The pedestrian results provide the clearest evidence for the measured descriptors: improvements in TP, false-positive rate, and AP also hold against the parameter-matched control. For cars, the comparison with FSHNet establishes a favorable operating point for the complete module, while the control results indicate that added parameterization also contributes to the gain.

Vehicles and pedestrians are typically observed in relation to nearby road or supporting surfaces. When their own returns are sparse, height relative to these surfaces and the distribution of neighboring measurements can provide spatial cues that are absent from the target points alone. SRCE makes these relationships available to the detector through geometric descriptors, without assigning a semantic label to the reference surface. They offer a plausible interpretation of the observed benefits, although the class differences cannot be attributed to surface relationships alone from the present results.

The source of neighboring measurements also affects context quality. A window may cover other parts of the target, curbs, vegetation, or adjacent objects. Occlusion and sparse sampling can shift the low-surface reference. Fixed windows are inexpensive to compute but cannot establish whether every measurement is relevant to the query. Selecting useful context may require visibility and query association as well as point count and position.

Waymo and STF illustrate different observation conditions. Some vehicle and pedestrian metrics improve, but changes do not cover every class, weather condition, and matching criterion. Adverse weather can simultaneously remove useful target returns and alter neighborhood distributions, as physical weather simulations also model changes in LiDAR observations \citep{fog}. The small weather groups do not identify a specific cause, but suggest that future designs should handle unreliable context rather than merely increase its volume.

\subsection{Implications for automated driving and study boundaries}
For a moving automated vehicle, the time at which a distant object becomes a reliable detection affects when tracking, prediction, and planning can use it. Earlier recognition of a vehicle or pedestrian can provide more response time, while false obstacles may disturb trajectory selection or trigger unnecessary braking. Evaluating distant sparse detection therefore requires both discovery capability and false-alert cost.

At the evaluated nuScenes operating points, SRCE increases distant ultra-sparse car and pedestrian detections while reducing their false positives. These results show that sensor-relative context can improve the use of measurements already available to a single-sweep detector. The additional evidence comes from the spatial organization of the current scan, without requiring another sensor or historical observations. This is relevant to vehicle perception when distant targets must be recognized from limited current observations.

The evaluation concerns single-sweep detection under a matched five-epoch training budget. The principal ten-class configuration has not been established across repeated seeds, and some cross-dataset sparse subsets contain few targets. Accordingly, the reported gains describe the evaluated detection settings; their persistence over time and their effects on downstream vehicle response remain subjects for further study.

Further work can address context reliability and detection continuity. Ray visibility, occlusion relationships, and local sampling density may improve fixed-window support selection. Temporal evaluation can then test whether additional detections form stable tracks. Together with fuller training and repeated experiments, these analyses would establish when measurement geometry produces sustained perception gains that can support vehicle decisions.

\section{Conclusion}
This paper presented SRCE, a measurement-informed context encoding method for ultra-sparse LiDAR object detection. The method uses the sensor origin and nearby observed surfaces as geometric references to organize the support, direction, and height of neighboring returns. A shared encoder and conditional residual fusion module incorporate this context into detection features, supplementing the limited geometry available from the target itself.

Under the matched five-epoch nuScenes protocol, SRCE increased correct detections of 40--50 m cars and pedestrians with one to five returns by 3.06\% and 10.98\%, respectively, while reducing their realized false-positive rates. Ten-class sparse mean center-distance AP increased by 0.4076 percentage points. The car and pedestrian detection--false-positive improvements persisted across all five evaluated development-budget settings. Separate Waymo and STF experiments extended the evaluation to different sampling and environmental conditions.

The results show that the geometric relationships surrounding sparse returns can provide useful detection evidence when object shape is poorly sampled. SRCE incorporates these relationships through an explicit sensor-relative representation whose contribution is learned from detection data. This use of existing measurements offers a practical approach to improving distant-object perception without additional sensors or historical scans.

\section*{Declaration of competing interest}
The authors declare that they have no known competing financial interests or personal relationships that could have appeared to influence the work reported in this paper.

\section*{Acknowledgements}
The authors gratefully acknowledge support from the National Natural Science Foundation of China [Grant Nos. 52394264 and 52372414].

\bibliographystyle{elsarticle-harv}
\bibliography{references}
\clearpage
\appendix
\section{Classwise false positives and sparse average precision}\label{app:classes}
\begin{table}[htbp]\centering\small
\caption{All ten classes: sparse GT; TP / class FP per frame; sparse center-distance AP (percent). Bold: best displayed value for each metric (more TP or AP; fewer FP).}\label{tab:classdetails}
\setlength{\tabcolsep}{4pt}\resizebox{\ifdim\width>\linewidth\linewidth\else\width\fi}{!}{\begin{tabular}{lrrGrG}\toprule
Class & GT & FSHNet & SRCE & AP (base) & AP (SRCE) \\\midrule
car & 5376 & 816 / 0.2748 & \textbf{841} / \textbf{0.2559} & \textbf{28.6412} & 28.5320 \\
truck & 525 & 6 / \textbf{0.1879} & \textbf{13} / 0.2123 & 0.0000 & 0.0000 \\
construction veh. & 99 & 0 / \textbf{0.1533} & 0 / 0.1730 & 0.0000 & 0.0000 \\
bus & 30 & 0 / \textbf{0.2300} & 0 / 0.2528 & 0.0000 & 0.0000 \\
trailer & 31 & 0 / 0.1317 & 0 / \textbf{0.1126} & 0.0000 & 0.0000 \\
barrier & 1291 & 0 / \textbf{0.2331} & \textbf{17} / 0.3731 & 2.1321 & \textbf{4.2075} \\
motorcycle & 94 & 0 / \textbf{0.0434} & \textbf{3} / 0.2850 & 0.0000 & 0.0000 \\
bicycle & 149 & 0 / \textbf{0.0085} & \textbf{1} / 0.1606 & 0.0000 & 0.0000 \\
pedestrian & 4285 & 428 / 0.5652 & \textbf{475} / \textbf{0.5184} & 37.9301 & \textbf{40.0240} \\
traffic cone & 714 & 15 / 0.5868 & \textbf{16} / \textbf{0.5416} & 7.9040 & \textbf{7.9193} \\
\bottomrule\end{tabular}}\end{table}

\FloatBarrier
\section{Operating-point differences}\label{app:budgets}
\begin{table}[htbp]\centering\small
\caption{Operating-point differences, SRCE minus FSHNet. Recall uses 5,376 cars or 4,285 pedestrians; FP differences are per 1,000 holdout frames, estimated from reported rates. Positive recall and negative FP favor SRCE.}\label{tab:budget}
\setlength{\tabcolsep}{4pt}\resizebox{\ifdim\width>\linewidth\linewidth\else\width\fi}{!}{\begin{tabular}{lrrGrr}\toprule
Class & Dev budget & TP (base) & TP (SRCE) & $\Delta$ recall (pp) & $\Delta$ FP/1,000 frames \\\midrule
car & 0.25 & 816 & 841 & +0.47 & -18.9 \\
car & 0.5 & 1127 & 1254 & +2.36 & -30.3 \\
car & 1.0 & 1485 & 1609 & +2.31 & -78.3 \\
car & 2.5 & 1768 & 1873 & +1.95 & -144.7 \\
car & 5.0 & 1863 & 1985 & +2.27 & -145.1 \\
pedestrian & 0.25 & 428 & 475 & +1.10 & -46.8 \\
pedestrian & 0.5 & 533 & 574 & +0.96 & -57.2 \\
pedestrian & 1.0 & 637 & 676 & +0.91 & -86.1 \\
pedestrian & 2.5 & 736 & 790 & +1.26 & -103.0 \\
pedestrian & 5.0 & 781 & 842 & +1.42 & -59.2 \\
\bottomrule\end{tabular}}\end{table}

\FloatBarrier
\section{Supplementary training repetitions and data partition}\label{app:seeds}
Historical three-seed comparisons against the constant-input control yield IoU-0.5 TP differences of $+57,-55,-21$, and IoU-0.7 differences of $+10,+29,+23$. Strict localization changes consistently in this small set, while looser detection and AP do not. These are single-class experiments with different target-count scope, not repetitions of the ten-class configuration. A separate post-selection split also gives lower sparse TP for the measured branch (2,297 versus 2,511, at FP/frame 3.8955 versus 3.8345), limiting a general claim of repeatable context superiority.

\begin{table}[htbp]\centering\small
\caption{Historical single-class runs: SRCE minus zero input. TP is restricted to cars with one to ten returns; AP differences cover all valid cars and are in percentage points.}\label{tab:evidence7}
\setlength{\tabcolsep}{3pt}\resizebox{\ifdim\width>\linewidth\linewidth\else\width\fi}{!}{\begin{tabular}{lrrr}\toprule
Seed & TP difference (0.5) & TP difference (0.7) & AP difference (pp) \\\midrule
666 & 57 & 10 & 1.2125 \\
777 & -55 & 29 & -1.1627 \\
888 & -21 & 23 & -0.8856 \\
Mean & -6.3333 & 20.6667 & -0.2786 \\
\bottomrule\end{tabular}}\end{table}

\begin{figure}[htbp]\centering
\includegraphics[width=\linewidth]{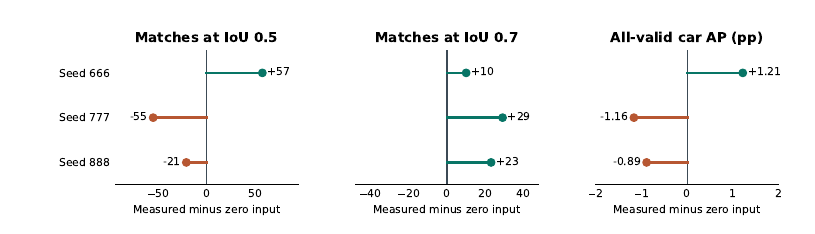}
\caption{Historical single-class measured-minus-constant-input differences across three seeds. TP uses one-to-ten-return cars; AP covers all valid cars. These are not repetitions of the ten-class main experiment.}\label{fig:seeds}
\end{figure}
\FloatBarrier
\section{STF weather strata}\label{app:weather}
\begin{table}[htbp]\centering\small
\caption{STF weather strata: sparse TP / class FP per frame. Thresholds were frozen before stratification; untagged does not imply clear weather. Bold: best displayed value for each metric (more TP or AP; fewer FP).}\label{tab:evidence5}
\setlength{\tabcolsep}{4pt}\resizebox{\ifdim\width>\linewidth\linewidth\else\width\fi}{!}{\begin{tabular}{lrrrrG}\toprule
Weather & Frames & Class & GT & FSHNet & SRCE \\\midrule
dense fog+snow & 45 & car & 8 & 3 / 0.2000 & 3 / 0.2000 \\
dense fog+snow & 45 & pedestrian & 3 & 0 / 0.1111 & 0 / 0.1111 \\
dense fog & 82 & car & 10 & 0 / 0.1341 & 0 / \textbf{0.0854} \\
dense fog & 82 & pedestrian & 1 & 0 / 0.0366 & 0 / \textbf{0.0000} \\
light fog+snow & 341 & car & 26 & 4 / 0.2493 & 4 / \textbf{0.2405} \\
light fog+snow & 341 & pedestrian & 27 & 1 / \textbf{0.0880} & \textbf{3} / 0.0938 \\
light fog & 44 & car & 5 & 1 / \textbf{0.1364} & \textbf{2} / 0.2045 \\
light fog & 44 & pedestrian & 2 & 0 / 0.0000 & 0 / 0.0000 \\
untagged & 790 & car & 75 & 9 / 0.3013 & \textbf{11} / \textbf{0.2899} \\
untagged & 790 & pedestrian & 182 & 4 / \textbf{0.3430} & \textbf{5} / 0.3519 \\
rain & 25 & car & 4 & 0 / 0.4000 & 0 / \textbf{0.3200} \\
rain & 25 & pedestrian & 3 & \textbf{1} / \textbf{0.3600} & 0 / 0.4800 \\
snow & 418 & car & 24 & \textbf{4} / \textbf{0.2153} & 3 / 0.2297 \\
snow & 418 & pedestrian & 47 & \textbf{2} / \textbf{0.2225} & 0 / 0.2368 \\
\bottomrule\end{tabular}}\end{table}

\FloatBarrier
\enlargethispage{4\baselineskip}
\section{Supplementary forward-time measurements}\label{app:timing}
The encoder adds 9,088 trainable parameters. Context construction, encoding, and fusion also contribute runtime beyond parameter storage. Table~\ref{tab:cost} reports the available historical single-class forward measurements against the equal-capacity control, separately from the principal ten-class results.
\begin{table}[htbp]\centering\small
\caption{Historical single-class forward timing, not an overhead comparison with original FSHNet. Batch one; the same 64 frames; ten warm-ups and three passes on the same GPU. Excludes data loading, preprocessing, host-to-device transfer, and serialization.}\label{tab:cost}
\begin{tabular}{lGr}\toprule
Measurement & SRCE & Without observed context\\\midrule
Total parameters & 13,053,550 & 13,053,550\\
Mean forward time (ms) & 104.82 & 106.34\\
Median forward time (ms) & 102.47 & 103.63\\
95th percentile (ms) & 112.95 & 120.30\\
Peak allocated memory (MiB) & 3,601.52 & 3,601.53\\\bottomrule
\end{tabular}\end{table}
The small timing difference is within the scope of sequential system measurements and is not interpreted as acceleration. A matched end-to-end latency and memory comparison with the original ten-class detector remains necessary to quantify deployment overhead.
\FloatBarrier
\end{document}